\newif\ifanon \anonfalse
\documentclass[conference]{IEEEtran}
\usepackage{times}
\usepackage[numbers]{natbib}
\usepackage{multicol}
\usepackage[bookmarks=true]{hyperref}
\hypersetup{pdftitle={How Far Is an IK Solution from the Closest Reachable Pose? Certified Optimality Gaps in Inverse Kinematics}, pdfauthor={\ifanon\else Haizhou Ge, Mengshuo Wang, Lei Han, Lu Shi, Guyue Zhou, Ruqi Huang\fi}}
\usepackage{amsmath,amssymb,amsfonts,amsthm,mathtools}
\usepackage{textcomp}
\usepackage{graphicx}
\usepackage{booktabs}
\usepackage{multirow}
\usepackage{xcolor}
\usepackage{url}
\usepackage[capitalize,noabbrev]{cleveref}
\theoremstyle{plain}
\newtheorem{lemma}{Lemma}
\newtheorem{hypothesis}{Hypothesis}
\newcommand{\R}{\mathbb{R}}
\newcommand{\norm}[1]{\lVert #1\rVert}
\newcommand{\fro}[1]{\lVert #1\rVert_{\mathrm F}}
\newcommand{\LB}{\underline{D}}
\newcommand{\UB}{\overline{D}}
\newcommand{\Dstar}{D^{\star}}
\newcommand{\pstar}{p^{\star}}
\newcommand{\Rstar}{R^{\star}}

\begin{document}
\title{How Far Is an IK Solution from the\\Closest Reachable Pose? Certified Optimality\\Gaps in Inverse Kinematics}
\ifanon
\author{Author Names Omitted for Anonymous Review.}
\else
\author{\IEEEauthorblockN{Haizhou Ge$^{1}$, Mengshuo Wang$^{1}$, Lei Han$^{2}$, Lu Shi$^{1,\dagger}$, Guyue Zhou$^{1,\dagger}$, Ruqi Huang$^{1,\dagger}$}
\IEEEauthorblockA{$^{1}$Tsinghua University \quad $^{2}$DISCOVER Robotics \quad $^{\dagger}$Corresponding authors\\
\{ghz23, wangms25\}@mails.tsinghua.edu.cn, leo.han@discover-robotics.com, lus@nvidia.com\\
zhouguyue@air.tsinghua.edu.cn, ruqihuang@sz.tsinghua.edu.cn}}
\fi
\maketitle
\begin{abstract}
We certify the optimality gap of an inverse kinematics (IK) solution. The certificate separates the unavoidable distance to the target from the extra distance left by the solver. This distinction matters for low-cost 5-DoF arms commanded with 6-DoF poses, where targets are usually unreachable. We specialize interval branch and bound with two problem-specific lower bounds that need only forward kinematics, bound the smallest weighted pose distance within the joint limits to 0.1\,mm, and export search trees that an independent checker verifies. On one core it certifies 188 of 202 unreachable synthetic targets within 300\,s each, against 133 for a tuned general-purpose rigorous optimizer. On the two 5-DoF arm models it is roughly a hundred times faster on targets both certify. The closest prior method's semidefinite relaxation leaves a median gap of 24\,mm there. Applied to public phone-teleoperation data, the certificates reveal that single-solution IK tracking can stall at joint limits. LeRobot's placo-based IK joint positions have gaps above 5\,mm on about 12\% of frames, nearly all with a joint at its limit. A frame-wise analytic-seed baseline reduces this rate to about 1\%. The rate of the placo-based IK varies across recordings and is 0.26\% on over 330{,}000 frames from 82 further datasets. On synthetic trajectories, 97\% of failing frames have a joint at its limit, and frame-wise analytic re-seeding resolves 98\% of them. The certificates provide an offline reference for frame-wise IK evaluation and distinguish target-arm incompatibility from avoidable solver error in teleoperation data.

\end{abstract}
\IEEEpeerreviewmaketitle

\section{Introduction}
\label{sec:intro}
Low-cost 5-DoF arms such as the SO-100/101~\citep{soarm} or the Koch arm~\citep{menagerie2022github}, supported by the LeRobot library~\citep{cadene2026lerobot}, are often teleoperated with 6-DoF pose targets, for instance from a phone~\citep{lerobotdata} or a hand tracker~\citep{chiche2026shadow}. The poses that a 5-DoF arm reaches form a set of dimension at most five, so a generic 6-DoF target is out of reach. In the initial and held-out sets of public phone-teleoperation data studied here, respectively $93\%$ and $61\%$ of the recorded targets are unreachable. Inverse kinematics (IK) on such an arm therefore solves a closest-pose problem. The weighted pose distance of its output to the target combines the unavoidable distance from the target to the closest reachable pose and the \emph{optimality gap}, the extra distance left by the solver. Reported errors, such as a mean IK position error of $36.4$\,mm for hand retargeting on an SO-101~\citep{chiche2026shadow}, leave these two sources entangled. Their separation provides a reference for evaluating IK solvers and measuring the benefit of solver changes. In teleoperation recordings, it distinguishes target-arm incompatibility from avoidable IK error frame by frame.

Separating them requires the global minimum of the pose distance within the joint limits, with proof. Local IK returns joint positions without a statement about the optimum. Analytic decompositions return least-squares answers per subproblem when the target is unreachable. Global IK methods impose the pose as a constraint, so an unreachable target is at best reported infeasible. The closest prior method, IKSPARK~\citep{wu2024ikspark}, admits unreachable targets and bounds the optimum by a semidefinite relaxation, but the bound need not be tight.

\begin{figure}[t]
\centering
\includegraphics[width=\columnwidth]{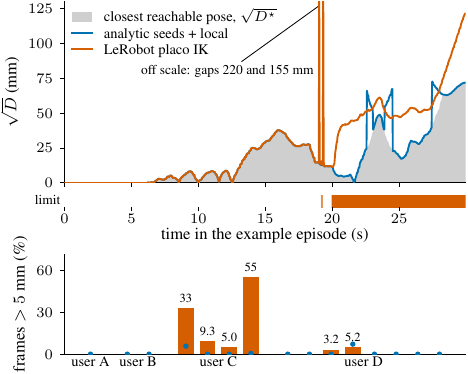}
\caption{The top panel shows one 30\,s episode of a public phone-teleoperation dataset. Gray marks the certified minimum weighted pose distance to each target. Orange shows the weighted pose distance of LeRobot's placo-based IK joint positions to the targets. From 20\,s until the episode ends 9.9\,s later, the optimality gap exceeds 5\,mm and reaches 50\,mm, with a joint at its limit (strip). Two single-frame spikes are off scale. Blue shows analytic seeds and local refinement on every frame, with gaps above 5\,mm in three short intervals. The bottom panel shows the share of frames with gaps above 5\,mm in each of the 15 episodes, for placo-based IK (bars) and re-seeding (dots).}
\label{fig:episode}
\end{figure}

We specialize interval branch and bound to enclose the global minimum weighted pose distance to $0.1$\,mm, with outward-rounded bounds and independently checkable search trees. We use this offline reference (\cref{fig:episode}) to test two hypotheses (\cref{sec:hyp}). We make three contributions.
\begin{itemize}
\item We introduce a method based on interval branch and bound for certifying the global minimum weighted pose distance to a target for serial revolute arms with joint limits.
\item We show that, on unreachable targets of the two 5-DoF arm models, the semidefinite bound is mostly too loose to resolve a $5$\,mm optimality gap. Our method reaches a $0.1$\,mm certificate width roughly a hundred times faster than a tuned general-purpose rigorous optimizer on targets both certify, in the paired median.
\item We show that single-solution IK tracking can leave large optimality gaps, often at joint limits. Re-seeding every frame resolves most such failures in recorded teleoperation data and synthetic trajectories.
\end{itemize}

\section{Related Work}
\label{sec:related}
\textbf{IK for unreachable targets.} Levenberg--Marquardt damping keeps least-squares IK robust whether or not the target is solvable~\citep{sugihara2011}, and RelaxedIK trades pose accuracy against smoothness and feasibility~\citep{rakita2018relaxedik}. Both are local. For the kinematic classes it covers, analytic decomposition~\citep{ostermeier2025eaik} returns all solutions of a reachable pose in microseconds and least-squares answers per subproblem otherwise. Recent work uses analytic solutions inside numerical optimization~\citep{cohn2026combining}. The optimality gap of these outputs remains unquantified. We use analytic solutions to initialize local IK. The certified reference then lets us measure the optimality gap of the resulting solutions.

\textbf{Global and convex IK.} Mixed-integer convex optimization~\citep{dai2019global}, polynomial optimization~\citep{trutman2022globally}, quadratically constrained programs~\citep{votroubek2024globally} and distance geometry~\citep{giamou2022convex} impose the pose as a constraint: they solve for a reachable pose and at best prove that an unreachable one is infeasible. IKSPARK~\citep{wu2024ikspark}, which extends~\citep{wu2023sdpik}, handles unreachable poses and joint limits; its relaxation gives a lower bound, and its rank-minimized solutions are not necessarily optimal~\citep{wu2025tcsdp}. \Cref{sec:h1} measures its bound on common targets.

\textbf{Interval methods and verified proofs.} Interval and branch-and-prune methods enclose all exact solutions of IK and related position problems~\citep{castellet1997interval,porta2009linear,yang2021interval}; they do not minimize a pose distance. Interval branch and bound for box-constrained optimization is classical~\citep{kearfott1992interval}, and the rigorous global optimizer IbexOpt~\citep{trombettoni2011ibexopt} applies to our objective in principle; we compare with it. Exporting a branch-and-bound proof to a small independent checker follows practice in integer programming~\citep{cheung2017vipr}.

\section{Problem and Method}
\label{sec:method}
\subsection{Problem}
\label{sec:problem}
A serial chain of $n$ revolute joints has forward kinematics $T(q)=\prod_{i=1}^{n} M_i\,\mathrm{Rot}_z(q_i)\,T_{\mathrm{tcp}}$ with fixed placements $M_i$. The joint limits $\ell_i\le q_i\le u_i$ define the joint box $Q=\prod_{i=1}^{n}[\ell_i,u_i]$. Let $(p(q),R(q))$ be the end-effector pose and $(\pstar,\Rstar)$ a target pose. The closest reachable pose minimizes the weighted pose distance $\sqrt{D}$ over $Q$,
\begin{equation}
  \Dstar=\min_{q\in Q} D(q),\qquad
  D(q)=\norm{p(q)-\pstar}^2+w\,\fro{R(q)-\Rstar}^2 .
  \label{eq:problem}
\end{equation}
We set $w=0.005\,\mathrm{m}^2$. To second order in the rotation angle $\theta$ this is $\norm{\Delta p}^2+0.01\,\theta^2$, matching the default relative orientation weight of LeRobot's placo-based local IK~\citep{duclusaud2025placo}, so $1$\,mm of $\sqrt{D}$ corresponds to $1$\,mm of position error or $0.01$\,rad of orientation error.

Our branch-and-bound method (\cref{sec:bb}) returns joint positions $\hat q\in Q$ and an interval $[\LB,\UB]$ with $\LB\le\Dstar\le D(\hat q)\le\UB$ and $\sqrt{\UB}-\sqrt{\LB}\le\delta=0.1$\,mm. We call this interval, together with the search tree that proves it, a certificate, and $\sqrt{\UB}-\sqrt{\LB}$ the certificate width. A target is unreachable if $\LB>0$, which proves that no configuration in $Q$ attains it. In \cref{sec:experiments} this coincides with $\sqrt{\UB}\ge0.1$\,mm.

The optimality gap of any configuration $q$ is $\sqrt{D(q)}-\sqrt{\Dstar}$. Since $\Dstar$ is known only to lie in $[\LB,\UB]$, the gap is known only to lie in the gap interval $[\sqrt{D(q)}-\sqrt{\UB},\,\sqrt{D(q)}-\sqrt{\LB}]$, whose width is the certificate width. The minimum $\sqrt{\Dstar}$ measures target unreachability, and the gap measures avoidable solver error under the same weighted pose distance. We classify a configuration as failing when the lower end of its gap interval exceeds $5$\,mm, and say that it matches the certificate if that lower end is below $1$\,\textmu m, which is optimality up to the certificate width. A configuration is on a joint limit if some joint is within $10^{-6}$\,rad of its limit.

\subsection{Branch and Bound}
\label{sec:bb}
The search is best first over boxes $B\subseteq Q$ and stops when $\sqrt{\UB}$ and the square root of the smallest lower bound among open boxes differ by at most $\delta$. The upper bound comes from local refinement of analytic seeds on the 5-DoF arms and, on the others, of the center of $Q$ and $15$ random starts, and of box midpoints during the search. Each box receives the maximum of several lower bounds on $D$: an interval evaluation of \cref{eq:problem} using an equivalent trace form for the rotation term, the mean-value form, a second-order form on narrow boxes, and the two bounds below, which the ablation in \cref{sec:h1} identifies as the ones that matter. If the enclosure of a partial derivative of $D$ on $B$ excludes zero, the minimum over $B$ lies on one face: $B$ is reduced to that face if it is a joint limit, and discarded otherwise, because $D$ then decreases beyond the face inside $Q$ and $B$ contains no global minimizer.

\textbf{Gauss--Newton dual bound.} Write $D(q)=\norm{r(q)}^2$ for the residual $r(q)\in\R^{12}$ that stacks $p(q)-\pstar$ and $\sqrt{w}\,\mathrm{vec}(R(q)-\Rstar)$. Let $B$ have midpoint $m$ and half-widths $\rho$, let $J$ be the Jacobian of $r$ at $m$, let $d_b$ be an interval-arithmetic upper bound over all of $B$ on the distance from the end effector to the axis of joint $b$, and let $K_{ab}=(d_{\max(a,b)}^2+2w)^{1/2}$.

\begin{lemma}
\label{lem:gn}
For every $y\in\R^{12}$ with $\norm{y}\le1$ and every $q\in B$,
\begin{equation}
  \sqrt{D(q)}\;\ge\; y^\top r(m)-\sum_i \bigl|(J^\top y)_i\bigr|\rho_i-\tfrac12\sum_{a,b}K_{ab}\,\rho_a\rho_b ,
  \label{eq:gn}
\end{equation}
\end{lemma}
\begin{IEEEproof}
With $q=m+\Delta$, Taylor's theorem with integral remainder along the segment in $B$ gives $r(q)=r(m)+J\Delta+E$. For $a\le b$ we have $\partial_a\partial_b p=\omega_a\times(\omega_b\times(p-o_b))$, where $\omega_b,o_b$ are the axis and origin of joint $b$, so its norm is at most $d_b$; the case $a>b$ follows by symmetry. Also $\partial_a\partial_b R=[\omega_a]_\times[\omega_b]_\times R$ has Frobenius norm at most $\sqrt2$. Hence $\norm{E}\le\tfrac12\sum_{a,b}K_{ab}\rho_a\rho_b$. Finally $\norm{r(m)+J\Delta}\ge y^\top(r(m)+J\Delta)\ge y^\top r(m)-\sum_i|(J^\top y)_i|\rho_i$ and $\sqrt{D(q)}=\norm{r(q)}\ge\norm{r(m)+J\Delta}-\norm{E}$.
\end{IEEEproof}
Since $\sqrt{D}\ge0$, the lower bound on $D$ is the square of the positive part of \cref{eq:gn}. Any $y$ in the unit ball is valid, so $y$ need not be exact; we take the normalized residual of an approximate minimizer of $\norm{r(m)+J\Delta}$ over $|\Delta_i|\le\rho_i$. The remainder is quadratic in the box widths. The same quantities choose the branching: $B$ is bisected at its midpoint along the joint $i$ that maximizes $\rho_i(\norm{J_{:,i}}+\sum_c K_{ic}\rho_c)$, an estimate of how far joint $i$ moves the residual within $B$.

\textbf{Split-chain bound.} For any $k$ write $T=A_kB_k$, where $A_k$ contains joints $1,\dots,k$ and $B_k$ the remaining joints and the tool. Since $A_k$ is rigid, with $Y_k=A_k^{-1}(\pstar,\Rstar)$,
\begin{equation}
  D(q)=\norm{p_{B_k}-p_{Y_k}}^2+w\,\fro{R_{B_k}-R_{Y_k}}^2,\qquad 0\le k\le n .
  \label{eq:split}
\end{equation}
$A_k$ is enclosed forward from the base and $B_k$ backward from the tool, so each side accumulates the overestimation of only its own joints. For each $k$, summing the infima of the squared components of \cref{eq:split} over these enclosures is a valid lower bound on $D$; the largest over $k$ is used on wide boxes.

\textbf{Parallel search.} For the seven-joint arm, one target is searched by many threads that share the upper bound; an idle thread takes boxes from the thread holding the smallest lower bound, and the stopping test is the serial one.

\subsection{Rigor and Independent Checking}
\label{sec:rigor}
All arithmetic that enters a bound is rounded outward, including sine and cosine~\citep{fousse2007mpfr}. Each placement rotation, stored in floating point and hence not exactly orthogonal, is replaced by its nearest rotation with the difference enclosed rigorously, so the certificate refers to an exact rigid model. Correctness still depends on the implementation of the search.

We therefore export the search tree and check it independently. A checker that shares no code or interval arithmetic with the search verifies the structure of the tree, every claimed sign condition, $D\ge\LB$ on every remaining leaf and $D(\hat q)\le\UB$, and the width $\sqrt{\UB}-\sqrt{\LB}\le\delta$ is confirmed in exact arithmetic. The checker's lower bounds are only the natural interval extension, a Cauchy--Schwarz bound on $\norm{r}$ and a monotonicity test; where they do not suffice it subdivides a leaf itself. Trusting a certificate therefore requires trusting only this small checker, not the search. A target with $\sqrt{\UB}\le\delta$ needs no search tree, because $\LB=0$ suffices.

\subsection{Hypotheses and Design}
\label{sec:hyp}
\begin{hypothesis}[a certified reference is computable where existing tools do not provide one]
\label{hyp:one}
For unreachable targets of kinematically deficient 5-DoF arms, the numerical semidefinite dual bound of the closest prior method, IKSPARK~\citep{wu2024ikspark}, lies more than $5$\,mm below the optimum on most targets, too much to judge an IK solution at that scale, whereas an interval branch and bound with the two bounds above closes the certificate width to $0.1$\,mm within an offline budget, for more targets and faster under the same single-core budget than the best tested configuration of a general-purpose rigorous optimizer.
\end{hypothesis}
\noindent\emph{Test.} On the unreachable targets of four arms, count the targets certified within $300$\,s and $1800$\,s on one core, and report the paired time ratio where both methods certify, the peak memory, and the distribution of the distance between the semidefinite bound and the certified optimum. \emph{What would weaken it.} A general-purpose optimizer that certifies as many 5-DoF targets in the same time, or a semidefinite bound within $5$\,mm on most of them, would falsify it. The six- and seven-joint arms test whether the conclusion extends beyond 5-DoF.

\begin{hypothesis}[Single-solution IK tracking stalls at joint limits with a large optimality gap]
\label{hyp:two}
Where IK that tracks one solution along a target trajectory has an optimality gap above $5$\,mm, its output mostly sits on a joint limit, more often than where it matches the certificate, and re-seeding every frame resolves most such frames. How often this happens on recorded teleoperation varies between recordings and is only estimated.
\end{hypothesis}
\noindent\emph{Why this is not one implementation's artifact.} A tracker that follows a single solution and converges stops at a KKT point of its own objective over the joint box: either that gradient vanishes in the interior, or at least one joint is at its limit. The dichotomy belongs to constrained local optimization, not to a solver; which branch is taken is empirical, and the two independent solvers tested here take the same one.
\noindent\emph{Test.} On synthetic trajectories of the 5-DoF arms, using both initializations in \cref{sec:setup}, compute the share of failing frames whose output is on a joint limit, its excess over that share on matching frames, and the share of failing frames that re-seeding the same frame resolves, with $95\%$ percentile bootstrap intervals over trajectories, stratified by arm and trajectory set; report six- and seven-joint arms. The re-seeded tracker augments candidates carried from the previous frame with analytic IK seeds for the current target, refines them with the bounded local solver, and switches from the tracked solution only when the best candidate improves weighted pose distance by more than $5$\,mm. On recorded frames, only estimate the same shares and the failure rate, with intervals from a bootstrap over users and then episodes. \emph{What would weaken it.} Intervals showing failing outputs mostly off the limits, or no more often on them than matching ones, or re-seeding that resolves fewer than half of the failures, would falsify it.

\section{Experiments}
\label{sec:experiments}
\begin{table*}[t]
\centering
\small
\caption{Certified References for the 202 Unreachable Synthetic Targets}
\label{tab:refs}
\begin{tabular}{@{}lrrrrr@{}}
\toprule
 & SO-101 (5R) & Koch (5R) & ViperX (6R) & Panda (7R) & Total \\
\midrule
Unreachable targets & 80 & 80 & 29 & 13 & 202 \\
\midrule
\multicolumn{6}{@{}l}{\emph{Interval branch and bound (ours), one core}} \\
\quad certified in 300\,s & 80 & 80 & 28 & 0 & \textbf{188} \\
\quad certified in 1800\,s & 80 & 80 & 29 & 4 & \textbf{193} \\
\quad median time, certified (s) & 1.3 & 0.6 & 17 & 815 &  \\
\quad peak memory & 519\,MB & 513\,MB & 642\,MB & 5.6\,GB &  \\
\midrule
\multicolumn{6}{@{}l}{\emph{General-purpose rigorous optimizer (IbexOpt), best configuration, one core}} \\
\quad certified in 300\,s & 59 & 73 & 1 & 0 & 133 \\
\quad certified in 1800\,s & 79 & 80 & 4 & 0 & 163 \\
\quad median time, certified (s) & 148 & 101 & 376 & -- &  \\
\quad peak memory & 22\,MB & 14\,MB & 48\,MB & 70\,MB &  \\
\quad time ratio to ours (both certified) & 131$\times$ (79) & 117$\times$ (80) & 57$\times$ (4) & -- &  \\
\midrule
\multicolumn{6}{@{}l}{\emph{Semidefinite relaxation (IKSPARK), numerical dual bound}} \\
\quad median gap to $\sqrt{\UB}$ (mm) & 24.5 & 23.6 & 2.4 & 2.3 & 20.3 \\
\quad gap $\le 0.1$\,mm & 0 & 0 & 3 & 0 & 3 \\
\bottomrule
\end{tabular}
\\[2pt]
\parbox{0.8\textwidth}{\footnotesize Certified denotes width $\le0.1$\,mm. Times are medians over targets certified within $1800$\,s. Time ratios are paired medians from those runs, with paired counts in parentheses. Memory is the largest process peak in those runs, including a runtime baseline of about $500$\,MB for ours. Semidefinite gaps are to $\sqrt{\UB}$, at most $0.1$\,mm above gaps to the optimum. With many threads, all $13$ Panda targets certify (\cref{sec:h1}).}
\end{table*}
\subsection{Setup}
\label{sec:setup}
\textbf{Arms.} We use two 5-DoF arm models, the SO-101~\citep{soarm} and the Koch v1.1~\citep{menagerie2022github}, in both of which joints 2--4 are parallel. We also use the six-joint ViperX 300s, with a spherical wrist, and the seven-joint Panda~\citep{menagerie2022github}.

\textbf{Synthetic targets.} We sample joint positions uniformly within their limits and use the corresponding poses exactly ($20\%$), rotated by $10^\circ$--$45^\circ$ and shifted by $1$--$5$\,cm ($60\%$), or given a random orientation and a shift of $10$\,cm standard deviation per axis ($20\%$). Of $100$ targets per arm, the $202$ unreachable ones are the targets of \cref{tab:refs}.

\textbf{Synthetic trajectories.} We generate $250$-frame target trajectories in three sets, from joint paths with small pose offsets, paths extending beyond the joint limits, and paths with larger pose offsets. We draw $20$ trajectories per set on SO-101 and Koch and $10$ on ViperX and Panda. Each trajectory is evaluated with two initializations, the certified first-frame solution and the generating path's first joint positions clamped to the limits. We evaluate every fifth frame (every 25th on Panda).

\textbf{Recorded targets.} We use two sets of public LeRobot phone-teleoperation data recorded with SO-100 and SO-101 arms~\citep{lerobotdata}. The initial set comprises eight datasets from four users, with $15$ episodes and $5{,}967$ valid frames at $30$\,Hz. The held-out set comprises $82$ datasets from $11$ users, with $1{,}755$ episodes and $335{,}687$ frames, $61\%$ of them unreachable, for the additional tests in \cref{sec:validation}. Each recorded action is the pose target passed to the placo-based local IK~\citep{duclusaud2025placo} used in this teleoperation pipeline and serves as the target in \cref{eq:problem}. Because the recordings omit the resulting joint positions, we solve the targets offline using this IK with its default weights and eight iterations. We call the resulting joint positions the placo-based IK joint positions. For recorded episodes, the placo-based IK and single-solution tracker run frame by frame, starting from the certified reference on the first frame and from the preceding output thereafter. By comparison, during data collection LeRobot initializes IK for each frame from the measured joint positions. We use the SO-101 kinematic model for both SO-100 and SO-101 recordings, matching LeRobot's model choice.

\textbf{Baselines.} IbexOpt 2.9.1~\citep{trombettoni2011ibexopt} is tuned over $20$ formulations and settings on $22$ of the $202$ targets, which stay in the evaluation (to its advantage); the best, residuals as auxiliary variables with ACID contraction and loup search off and smear-sum bisection, is reported throughout, and it receives our optimum as its initial upper bound and stops at the same certificate width. IKSPARK is re-implemented from the paper with our $D$ and its relaxation and its reachable-target success rates are reproduced by the authors' public code; its bound is numerical (Clarabel, checked with MOSEK) and not a certificate. Besides the placo-based IK, the IK baselines are three bounded-local baselines, which we call the analytic-seed, 8-start, and 64-start baselines. For recorded targets, the analytic-seed baseline refines all EAIK~\citep{ostermeier2025eaik} seeds (up to four per frame), while the other two refine 8 or 64 uniformly sampled joint positions per frame; each retains the result with the lowest weighted pose distance. For synthetic tracking on Panda, we pool EAIK seeds with joint 7 fixed at the midpoints of eight equal subintervals of its range, then refine all seven joints.

\textbf{Timing.} We measure runtimes on a shared $128$-core server, with CPU affinity restricted to selected idle physical cores. The comparison with IbexOpt uses one thread per target and the same wall-clock budgets, with compilation overhead excluded.

\begin{table}[t]
\centering
\footnotesize
\setlength{\tabcolsep}{3pt}
\caption{Certified Optimality Gaps on Recorded Targets}
\label{tab:ik}
\begin{tabular}{@{}lrrrr@{}}
\toprule
\emph{Recorded data} & match & $>5$\,mm & max & epi- \\
(5{,}967 frames) & (\%) & (\%) & (mm) & sodes \\
\midrule
LeRobot placo IK, 8 iterations & 72.1 & 12.3 & 220 & 6/15 \\
LeRobot placo IK, converged & 72.3 & 11.9 & 221 & 6/15 \\
analytic seeds + local & 98.4 & 1.2 & 167 & 3/15 \\
1 start + local & 95.8 & 1.6 & 144 & 6/15 \\
8 starts + local & 99.5 & 0.2 & 76 & 4/15 \\
64 starts + local & 100.0 & 0 & 0 & 0/15 \\
\bottomrule
\end{tabular}
\\[2pt]
\parbox{\columnwidth}{\footnotesize Match denotes outputs matching the certificate. $>5$\,mm denotes a gap surely above $5$\,mm. Max is the largest lower end of the gap interval. Episodes counts those with such a frame, of $15$.}
\end{table}
\subsection{\texorpdfstring{\cref{hyp:one}}{Hypothesis \ref*{hyp:one}}: Certified References}
\label{sec:h1}
Within $300$\,s our method certifies $188$ of the $202$ targets, against $133$ for IbexOpt (\cref{tab:refs}). On the two 5-DoF arm models IbexOpt nearly catches up by $1800$\,s, but where both certify ours is more than $100$ times faster. On the six-joint arm IbexOpt certifies only $4$ of the $29$ targets within $1800$\,s.

Panda is the case for many cores. With 64 threads and at most $5\times10^8$ evaluations, ten of its thirteen unreachable targets certify (median $78$\,s); the farthest three need $5\times10^9$ evaluations, $9$ to $22$ minutes on $44$ threads. With that budget, $300$ further Panda targets and $300$ trajectory frames all certify.

\textbf{Independent check.} The checker of \cref{sec:rigor} accepts the certificates of $199$ of the $202$ targets in \cref{tab:refs}, all but the farthest three Panda targets, of all $5{,}568$ unreachable frames of the initial recordings, and of $204{,}813$ of the $204{,}816$ unreachable held-out frames; the three held-out frames it does not confirm keep only their upper bound. It rejects all five deliberately corrupted certificates. The further Panda targets and the synthetic trajectories were not checked.

\textbf{Ablation.} On the 5-DoF and six-joint targets, removing the Gauss--Newton bound costs $7$ to $20$ times as many evaluations on targets certified both ways, and removing the split-chain bound costs $4.6$ to $12$ times. With all four of the extra bounds off, only $16$ and $25$ of $80$ 5-DoF targets and none of the $29$ six-joint targets certify within $5\times10^6$ evaluations. The second-order form and monotonicity test leave the median unchanged.

\textbf{Semidefinite bound.} The relaxation bound is too loose to give the gap of an unreachable 5-DoF target: its median distance to $\sqrt{\UB}$ is about $24$\,mm there, ten times that on the six- and seven-joint arms. The bound is surely more than $5$\,mm below the optimum on $146$ of the $160$ 5-DoF targets and on $16$ of the $42$ ViperX and Panda targets.

\subsection{\texorpdfstring{\cref{hyp:two}}{Hypothesis \ref*{hyp:two}}: IK Against the Reference}
\label{sec:h2}
\textbf{Recorded data.} On $93\%$ of the $5{,}967$ frames the target is unreachable. The median certified minimum weighted pose distance is $13.4$\,mm, the 90th percentile $91$\,mm. These distances quantify the mismatch between the recorded targets and the arm's reachable poses. In this offline evaluation, the placo-based IK joint positions have a gap above $5$\,mm on $732$ frames ($12.3\%$, \cref{tab:ik}). Of these failing frames, $690$ ($94\%$) are on a joint limit, against $5.5\%$ of frames that match the certificate. Under the default objective used by this placo-based IK, these joint positions have a higher objective value than the certified joint positions on all $732$ frames. On $725$ frames, their position error alone exceeds $5$\,mm.

The analytic-seed baseline brings the failure rate to $1.2\%$, and the 8-start baseline resolves $728$ of the $732$ placo-based IK failures. Median runtimes per frame for the analytic-seed, 8-start, and 64-start baselines are about $25$\,\textmu s, $90$\,\textmu s, and $0.74$\,ms, respectively. For at most $4$ recorded frames, the certificate cannot determine whether the gap exceeds $5$\,mm. These recorded-data rates are specific to the inspected recordings: one user's four episodes account for $715$ of the $732$ placo-based IK failures, and the local tracker fails on $30\%$ of another user's frames where the placo-based IK does not.

\textbf{Synthetic trajectories.} Pooling the two 5-DoF models and both initializations, $97\%$ $[95, 99]$ of $2{,}195$ failing frames sit on a limit, $72$ $[66, 77]$ points more than matching frames, and re-seeding resolves $98\%$ $[96, 99]$ of them. Per arm, $95\%$ (SO-101) and $100\%$ (Koch) of the failing frames sit on a limit, but only $54\%$ of the $87$ in the SO-101 set with small pose offsets; re-seeding resolves $98\%$ on each arm. On ViperX and Panda every failing frame sits on a limit and re-seeding resolves $99.9\%$ and $100\%$. These results support \cref{hyp:two}.

\subsection{Tests on Additional Data}
\label{sec:validation}
\textbf{Held-out set.} One user contributes $67\%$ of the episodes. The verified certificates establish a gap above $5$\,mm on $875$ frames ($0.26\%$); three further frames remain unclassified because the independent checker did not confirm their certificates. The $875$ confirmed failures occur in $13$ of $1{,}755$ episodes across four users. Among them, the estimated share with a joint on a limit is $80\%$ $[27, 100]$, compared with $32\%$ of frames that match the certificate. Eight random starts on the same frames resolve $870$ of the $875$, at least $95\%$ for each user with failures. The observed on-limit share is $100\%$ for three users and $28\%$ ($66/238$, $[24, 36]$) for the fourth.

\textbf{Additional synthetic targets.} In $300$\,s we certify all $160$ unreachable 5-DoF targets against $132$ for IbexOpt, and $18$ of $20$ against $3$ on ViperX; on the $159$ 5-DoF targets both certify within $1800$\,s we are a median $129$ times faster. The numerical SDP bound lies more than $5$\,mm below the certified optimum on $133$ of the $160$ 5-DoF targets. These results support \cref{hyp:one}.

\section{Discussion and Conclusion}
\label{sec:conclusion}
We presented a method based on interval branch and bound for certifying IK optimality gaps. The certificates separate target unreachability from avoidable solver error, providing an offline reference for IK evaluation and target-arm compatibility in teleoperation recordings. They reveal large gaps in single-solution tracking, often at joint limits. On synthetic trajectories, $97\%$ of failing frames sit on a joint limit, and frame-wise analytic re-seeding resolves $98\%$ of them.

\textbf{Limitations.} The certificates apply to a fixed kinematic model with joint limits. Physical execution also depends on model accuracy, collision constraints and dynamics. The objective is minimized independently at each target, so the frame-wise optima need not form a smooth joint trajectory. Certifying difficult targets on the seven-joint Panda takes minutes even with tens of cores. Analytic re-seeding needs a chain that decomposes, or a locked joint.

\textbf{Open.} We plan to compare tracked and per-frame re-seeded joint sequences using inter-frame joint changes alongside optimality gaps, testing whether lower gaps coincide with larger joint changes. Further evaluation will examine how random first-frame initializations affect single-solution tracking. Models, targets and checker are to be released, together with a rigorous semidefinite bound and a multi-core IbexOpt.

\clearpage
{\small\setlength{\bibsep}{0.5pt plus 0.3pt}
\bibliographystyle{plainnat}
\bibliography{references}}
\end{document}